\documentclass[journal]{IEEEtranTIE}
\usepackage[T1]{fontenc}
\usepackage{placeins}

\usepackage{graphicx,amsmath,amssymb,cite,booktabs,array,url,multirow}
\usepackage{xcolor}
\definecolor{IEEElinkorange}{RGB}{255,102,0}
\usepackage[colorlinks=true,citecolor=blue,linkcolor=IEEElinkorange,urlcolor=blue,breaklinks=true]{hyperref}
\makeatletter
\newcommand{\standalonesubsubsection}{\@startsection{subsubsection}{3}{\parindent}{0ex plus 0.1ex minus 0.1ex}{0.01ex}{\normalfont\normalsize\itshape}}
\makeatother
\begin{document}

\title{RoboMo: Bridging Humanoid Motion Generation and Whole-Body Dynamics via a Motion-Tracker-Guided Differentiable World Model}

\author{Chenhui Dong\textsuperscript{a,b,c}, Zhipeng Wang\textsuperscript{a,b,c,d,e,*}, Haozhe Xu\textsuperscript{b,c},\\ Wenhao Feng\textsuperscript{b,c}, Yifei Zhao\textsuperscript{a,b,c}, Yanmin Zhou\textsuperscript{a,b,c,d,e}, and Bin He\textsuperscript{a,b,c,d,e}
\thanks{\textsuperscript{a}Frontiers Science Center for Intelligent Autonomous Systems, Tongji University, Shanghai 201109, China.}
\thanks{\textsuperscript{b}National Key Laboratory of Autonomous Intelligent Unmanned Systems, Shanghai 201109, China.}
\thanks{\textsuperscript{c}Shanghai Institute of Intelligent Science and Technology, Tongji University, Shanghai 201109, China.}
\thanks{\textsuperscript{d}Department of Control Science and Engineering, College of Electronics and Information Engineering, Tongji University, Shanghai 201804, China.}
\thanks{\textsuperscript{e}Shanghai Artificial Intelligence Laboratory, Shanghai 200030, China.}
\thanks{\textsuperscript{*}Corresponding author: Zhipeng Wang.}}

\maketitle

\begin{abstract}Humanoid robots have made significant progress in motion control and whole-body motion tracking in recent years. However, existing systems predominantly rely on preplanned motion trajectories or teleoperation commands. Enabling humanoid robots to achieve autonomous and stable whole-body motion control driven by high-level task instructions remains a key challenge. To this end, this paper presents RoboMo, a condition-driven whole-body motion generation and control framework for humanoid robots. First, RoboMo employs modality-specific conditioning representations to extract semantic information from text and hierarchical temporal features from music. These representations guide a latent-space conditional diffusion model to progressively denoise standard Gaussian noise and generate the target latent motion sequence. To further support long-horizon motion generation, we introduce a motion masking mechanism during training that unifies conditional motion generation and motion prediction within a single framework. Building on this mechanism, semantic decomposition breaks down long textual instructions into multiple local semantic segments and generates the corresponding local motion segments. Meanwhile, context-conditioned motion prediction generates smooth transitions between consecutive segments. However, kinematic plausibility alone does not guarantee stable execution on physical robots. To address this issue, we construct a differentiable robot world model guided by a motion tracking policy to perform dynamical rollouts of generated motions. The resulting tracking errors are backpropagated through a differentiable computational pipeline to guide the generated motion distribution toward the robot's dynamically feasible region. Extensive experiments are conducted on two generation tasks: text-driven motion generation and music-driven dance generation. Simulation and real-world experiments demonstrate that RoboMo can generate diverse, long-horizon whole-body motions in response to conditioning instructions, while the proposed motion-tracking-policy-guided physical feedback optimization effectively enhances the physical executability of the generated motions. Project website: \url{https://Robo-Mo.github.io}.\end{abstract}


\markboth{}{}

\begin{figure*}[!tp]
\centering
\includegraphics[width=\linewidth]{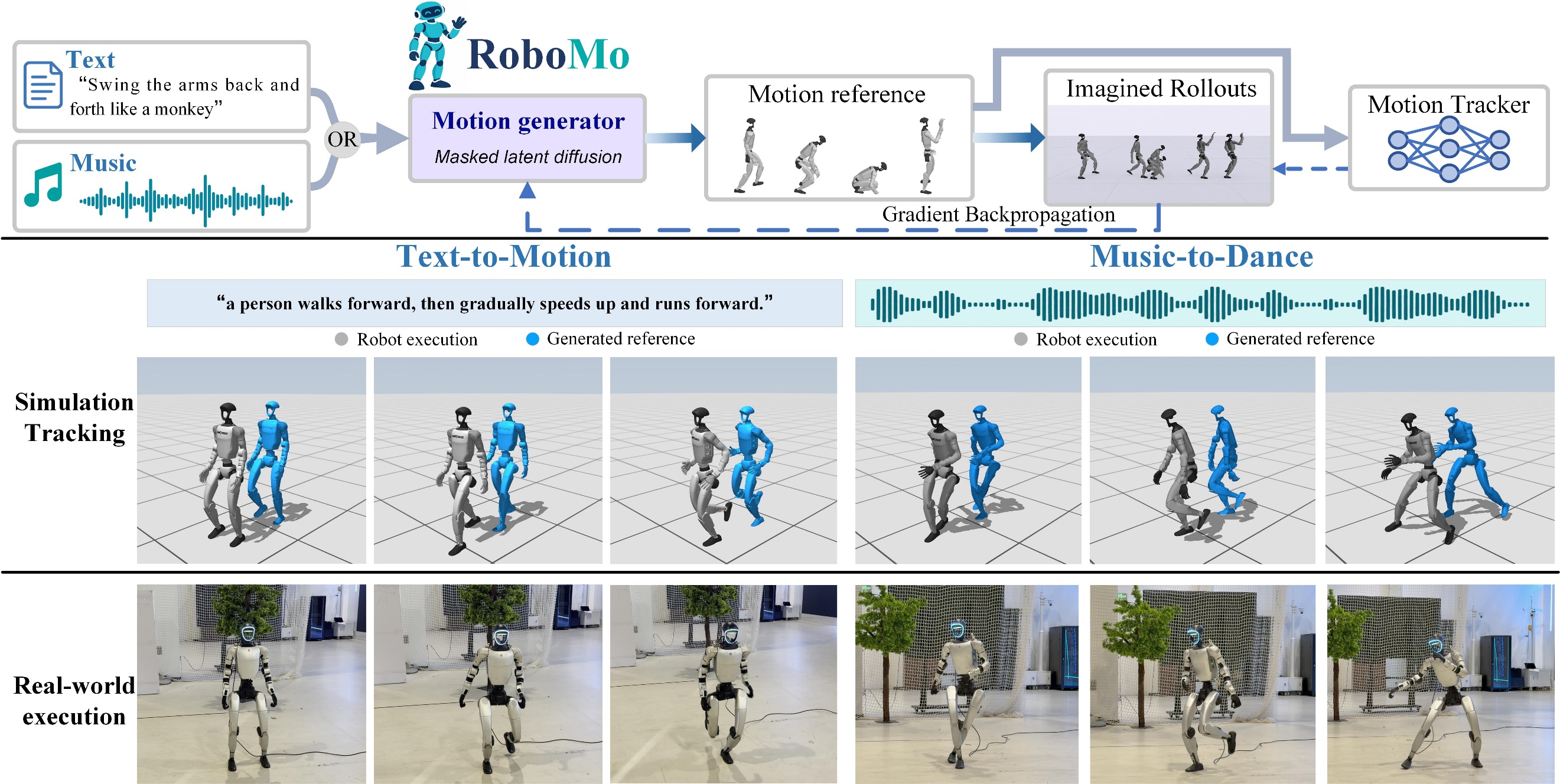}
\caption{RoboMo is a latent-space masked diffusion framework for whole-body motion generation and control of humanoid robots. It jointly models motion generation and motion prediction, while incorporating a motion-tracker-guided dynamics model to provide physical feedback for optimizing generated motions. Building on this design, RoboMo enables the stable execution of long-horizon, condition-driven whole-body motions and ensures natural transitions between different motion segments. }\label{fig:1}
\end{figure*}

\section{Introduction}

Humanoid robots, as general-purpose robotic hardware platforms for embodied intelligence, have attracted considerable attention owing to their versatile locomotion capabilities and human-like manipulation skills \cite{gu2026humanoid}. They offer substantial potential in industrial manufacturing, logistics, and public services \cite{sartore2026towards}. Building on these capabilities, developing intelligent humanoid robotic systems that integrate autonomous reasoning with stable control to accommodate diverse task requirements has become an important research direction \cite{gu2026evolution,lagomarsino2026intuitive}.

Reinforcement learning has substantially advanced humanoid motion control in recent years \cite{sun2024leveraging,dong2026hafo,zhou2026returnloco,radosavovic2024real}. Nevertheless, learning natural, coordinated, and expressive behaviors from scratch remains challenging due to high-dimensional joint spaces, coupled dynamics, and dynamic balance constraints \cite{bao2025deep}. Large-scale, high-quality human motion datasets provide rich priors for learning complex whole-body behaviors. Retargeting human motions into executable robot reference trajectories has established reference motion tracking as an important paradigm for humanoid whole-body control \cite{liao2026beyondmimic,chen2025gmt,xie2026kungfubot,he2024omnih2o,luo2026sonic,liao2026supermimic}.

However, most existing whole-body control systems rely on predefined motion trajectories or continuous human teleoperation. Predefined trajectories are fixed before execution, making it difficult to adapt motion dynamically to different instructions. Teleoperation supports online control but requires a continuous stream of motion-capture data from the operator, creating a strong dependence on real-time human involvement. Therefore, a more flexible motion generation mechanism is needed to generate natural, coherent, and semantically consistent whole-body motions for humanoid robots based on conditioning instructions.

A natural approach is to adopt a hierarchical framework that integrates motion generation with motion tracking \cite{liao2026beyondmimic,huang2026omg,he2024omnih2o,luo2026sonic,xie2026textop}. Inspired by the functional hierarchy of biological motor control systems, this architecture functionally decouples high-level motion generation from low-level motion execution. Specifically, the high-level model is responsible for interpreting conditioning information and generating whole-body motion references, while the low-level motion tracking policy handles motor coordination, joint-level control, and dynamic balance. This hierarchical design provides an effective approach to high-level condition-driven whole-body motion control, but several key challenges remain. First, existing training datasets consist primarily of short motion clips, limiting the ability of generative models to capture long- horizon motion patterns \cite{shafir2024human}. Long-horizon motion generation involves more than simply concatenating multiple short clips. It also requires maintaining temporal consistency and ensuring coherent transitions between consecutive motions. Consequently, extending generation to longer sequences often results in unnatural motion transitions and degraded generation quality. Second, high-level generators and low-level controllers are typically trained independently. Without feedback from robot execution, generator optimization remains largely confined to kinematic motion quality. Incorporating execution feedback into generator training is itself difficult. Conventional physics simulators generally use nondifferentiable numerical procedures, preventing direct gradient propagation from robot execution errors to generator parameters \cite{aljalbout2025reality}. Although differentiable physics enables gradient-based optimization, humanoid robots have complex multibody dynamics and frequently changing contact states. Nonsmooth contact dynamics can cause gradient discontinuities and biased estimates during backpropagation \cite{zhong2022differentiable}. Multistep backpropagation through long dynamical rollouts further increases gradient instability \cite{shu2026same}.

Motivated by these challenges, this paper aims to develop a framework for generating semantically consistent, long-horizon whole-body motions from high-level conditions while enhancing their physical executability on humanoid robots. The main contributions are summarized as follows.

1) A latent-space conditional diffusion framework is developed for humanoid whole-body motion generation.  Specifically, the motion VAE compresses high-dimensional continuous motions into a compact latent space, where conditional diffusion enables more efficient and stable motion synthesis. Building on this framework, a masked motion completion mechanism is introduced to guide the model in learning temporal structures within continuous motion sequences, thereby unifying accurate motion generation and motion in-betweening within a single framework.

2) A closed-loop feedback pathway between the high-level generator and low-level controller enables dynamics-aware optimization of the motion generation model. The robot world model performs closed-loop dynamical rollouts of diffusion-generated motions, with execution tracking errors backpropagated through the execution pipeline as feedback signals to enhance motion executability.

3) Extensive simulation and real-world experiments demonstrate that RoboMo generates diverse, highly dynamic whole-body motions from text and music while maintaining both motion generation quality and robot execution accuracy. Additional evaluations on an independent test set further assess its generalization capability and long-horizon generation performance.

\section{Related Work}

\subsection{Humanoid Whole-Body Motion Control}

Task-specific reward design alone is often insufficient to produce natural and human-like movements across diverse whole-body tasks. By incorporating human motion priors, reference-based imitation learning provides effective guidance for policy learning, improving both learning efficiency and control performance.

Early studies focused on high-quality tracking of limited motion sets. ASAP \cite{he2025asap} uses phase-based tracking and real-robot data to calibrate simulated dynamics, improving the tracking of highly dynamic motions. BeyondMimic \cite{liao2026beyondmimic} combines a unified tracking objective with adaptive sampling that emphasizes difficult segments, enabling stable, high-quality tracking of diverse dynamic whole-body motions. Recent work has shifted toward tracking large and diverse human motion datasets with a single policy. GMT \cite{chen2025gmt} introduces a Motion Mixture-of-Experts architecture to model motions of different difficulties and patterns within a unified tracking policy. Any2Track \cite{zhang2026track} further improves motion tracking robustness in complex real-world environments through a history-based dynamics adaptation module, enabling a single policy to track diverse motions while adapting online to external disturbances.

As training data, computational resources, and model capacity increase, recent studies have explored behavior foundation models for humanoid control. SONIC \cite{luo2026sonic} formulates motion tracking as a scalable control pretraining task. By jointly modeling diverse human motions, it learns a general control policy spanning natural whole-body behaviors and supports commands from video, virtual reality, and other modalities. BFM-Zero \cite{li2026bfm} uses unsupervised reinforcement learning to learn a unified task representation. A single policy performs zero-shot control from different task prompts, supporting motion tracking, goal reaching, and reward optimization without task-specific training. HoloMotion \cite{chen2026holomotion} further expands behavioral coverage using heterogeneous data, combining motions reconstructed from in-the-wild videos, high-quality motion capture, and self-collected motions. A sparse MoE Transformer and sequence-level PPO improve temporal modeling and training efficiency, enabling zero-shot whole-body tracking of unseen motions and deployment on physical robots.

These studies improve the tracking accuracy, generalization, and task versatility of low-level humanoid policies. However, they mainly rely on teleoperation or predefined reference trajectories. Generating natural and semantically consistent whole-body motions from high-level conditioning inputs, such as text and music, remains a key challenge in humanoid robotics.

\subsection{Condition-Driven Motion Generation}

Conditional human motion generation has advanced substantially in animation and virtual character modeling. T2M-GPT \cite{zhang2023generating} uses a VQ-VAE to encode continuous human motions as discrete tokens and a GPT model to generate motions from text. MDM \cite{tevet2022human} applies diffusion to text-to-motion generation, producing natural and diverse sequences through iterative denoising. UDE \cite{zhou2023ude} explores a unified multimodal framework in which a single model generates human motions from both text and music. These methods primarily target animation and virtual characters, emphasizing visual quality and semantic consistency.

Recent work extends conditional motion generation to humanoid robots. TextOp \cite{xie2026textop} employs an autoregressive latent diffusion model conditioned on text instructions and motion history to generate short-horizon motion references. It also introduces a DoF-based robot-skeleton representation tailored to the robot's joint structure and kinematic constraints. OMG \cite{huang2026omg} introduces a unified multimodal motion generation framework based on a Diffusion Transformer, integrating language, audio, and human motion references through a shared diffusion backbone. A pretrained motion tracking policy then enables the execution of generated motions as multimodal whole-body control. Kimodo \cite{rempe2026kimodo} applies DDPM-based diffusion in explicit motion space. A two-stage Transformer separately models root and body motions, with kinematic constraints supporting controllable generation. By combining high-level generation with low-level tracking, these methods connect conditioning inputs to robot execution and offer a route toward general-purpose humanoid control.

\begin{figure*}[!tp]
\centering
\includegraphics[width=\linewidth]{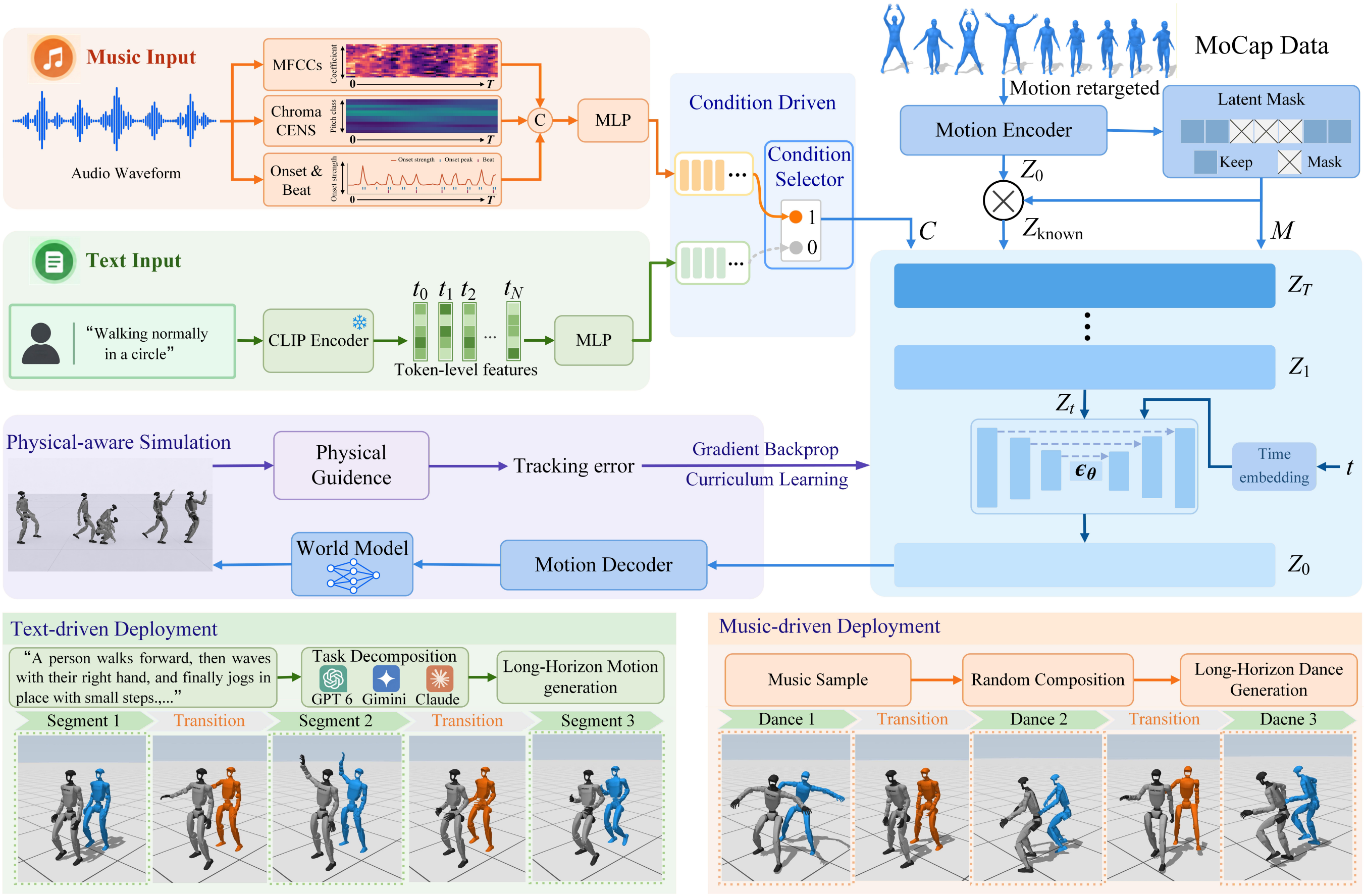}
\caption{Overview of RoboMo. The framework consists of four key components: (a) First, the retargeted robot reference motions are mapped into a compact motion latent space, and modality-specific condition representations are constructed. (b) A masked conditional diffusion model learns the motion distribution in latent space. (c) Furthermore, a physical feedback optimization mechanism is introduced to guide the generated motions toward robot-executable references that satisfy the robot's dynamic constraints. (d) Task decomposition and transition prediction support long-horizon motion generation, while a whole-body tracking policy produces joint commands.}\label{fig:2}
\end{figure*}

Despite the progress made in condition-driven humanoid motion generation, existing methods still face two major limitations. First, existing conditional motion generation methods primarily focus on short motion clips and struggle to capture long-horizon motion patterns, often resulting in degraded generation quality and reduced condition consistency during long-sequence generation. Second, existing approaches typically adopt a hierarchical training architecture in which the high-level motion generator and low-level control policy are trained independently. The generator primarily relies on retargeted motion data to produce robot kinematic references, without effective guidance from actual robot execution, making it difficult to ensure that the generated motions are compatible with the robot's dynamics.

\section{Method}

This paper proposes a humanoid whole-body control framework driven by high-level task conditions. Given a text or music input $\mathbf c\in\mathbb R^{k\times d}$, the framework generates semantically consistent, long-horizon whole-body motions $\mathbf M=\{\mathbf m_1,\ldots,\mathbf m_T\}$ for stable tracking on a physical humanoid robot. The overall framework is illustrated in Fig.~\ref{fig:2}.

\subsection{Condition Representation}

Modality-specific condition encoders are developed to provide conditioning inputs for subsequent whole-body motion generation. For text, a pretrained CLIP encoder \cite{radford2021learning} extracts token-level semantic features from natural-language instructions. These features are then projected into the motion generator's conditioning space through a multilayer perceptron (MLP).

The music representation combines acoustic, pitch, and rhythmic information. Specifically, mel-frequency cepstral coefficients (MFCCs) are extracted from the input audio $\psi$ to obtain acoustic features $f_M$, capturing spectral characteristics and their temporal evolution. Chroma CENS features $f_C$ describe pitch and melodic structure, while onset strength and beat detection provide rhythmic features $f_B$ \cite{bhattacharya2024danceanyway}. Concatenating these features along the feature dimension yields the music conditioning representation $C^{\mathrm{music}}=[f_M;f_C;f_B]$.

\subsection{Masked Conditional Motion Diffusion}

To improve the efficiency of high-dimensional whole-body motion generation, the motion variational autoencoder (VAE) \cite{starke2022deepphase,li2024walkthedog} is employed to map high-dimensional motion sequences into a compact motion latent space. Given a normalized motion sequence $X$, the encoder $E$ extracts temporal features using one-dimensional convolutions. Two temporal downsampling stages reduce the sequence resolution to approximately $1/4$ of its original value. The encoder then parameterizes the latent distribution through $\mu $ and $\sigma $, and reparameterization yields the latent motion representation:

\begin{equation}z_0=\mu+\sigma\odot\epsilon,\quad\epsilon\sim\mathcal N(0,I)\end{equation}

Building on this representation, a masked conditional diffusion model \cite{chen2023executing} is further developed to learn the conditional probability distribution of latent motion representations given the input conditions. The forward process progressively adds Gaussian noise to the clean motion representation ${z}_{0}$, with $q(z_{1:T}\mid z_0)=\prod_{t=1}^Tq(z_t\mid z_{t-1})$. At diffusion step $t$, the forward transition is defined as follows:

\begin{figure*}[!tp]
\centering
\includegraphics[width=\linewidth,height=.28\textheight,keepaspectratio]{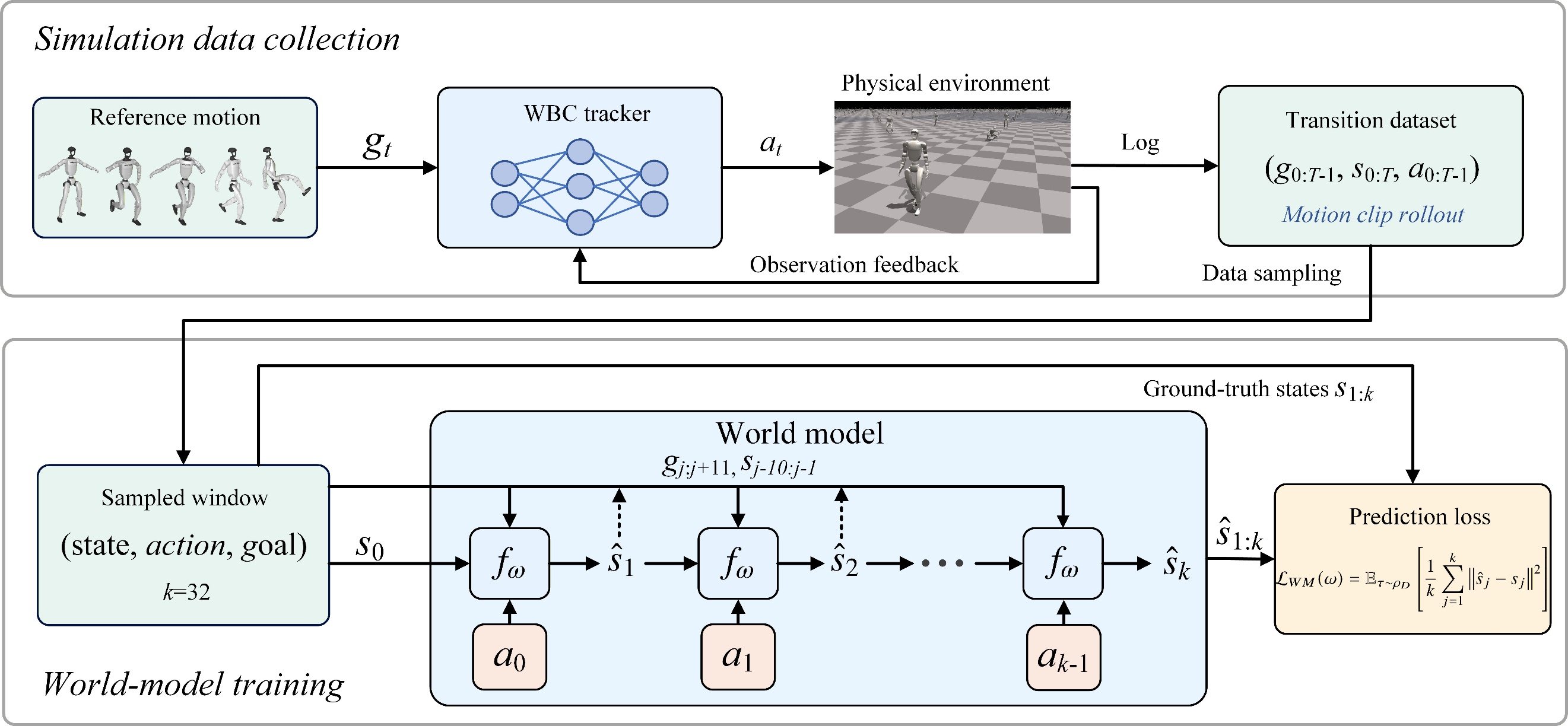}
\caption{Training pipeline of the motion-tracker-guided robot world model.}\label{fig:3}
\end{figure*}

\begin{equation}q(z_t\mid z_{t-1})=\mathcal N(z_t;\sqrt{1-\beta_t}z_{t-1},\beta_t I)\end{equation}
where $\beta_t$ is the predefined noise-schedule parameter. As noise is progressively added over multiple diffusion steps, the latent representation gradually converges to a standard Gaussian distribution. In practice, the reparameterization trick \cite{ho2020denoising} allows the direct sampling of a noisy latent representation at any diffusion timestep using the closed-form expression of the forward diffusion process.

\begin{equation}z_t=\sqrt{\bar\alpha_t}z_0+\sqrt{1-\bar\alpha_t}\epsilon\end{equation}
where $\bar\alpha_t=\prod_{i=1}^t(1-\beta_i)$ denotes the cumulative noise-schedule coefficient. For reverse denoising, this paper introduces masked motion modeling during training \cite{chen2023humanmac}. The mask $M$ partitions the latent sequence into observed and missing regions. Specifically, ${M}_{t}=0$ indicates that the corresponding latent representation is known, whereas ${M}_{t}=1$ indicates that the corresponding position is to be predicted by the diffusion model.

The denoising network takes the noisy latent state ${z}_{t}$, contextual motion latents $z_0^{\mathrm{known}}=(1-M)\odot z_0$, diffusion step $t$, condition representation $c$, and motion mask $M$ as inputs. The network $\epsilon_\theta(\cdot)$ is trained to predict the Gaussian noise $\epsilon$ injected during the forward process. Reverse diffusion $\hat z_0=(z_t-\sqrt{1-\bar\alpha_t}\hat\epsilon)/\sqrt{\bar\alpha_t}$ recovers the clean motion representation $z_0$, and the decoder $\hat X=D(\hat z_0)$ maps it back into motion space. When the entire motion mask ($M$) is set to 1, the model generates a complete motion sequence based on the conditioning information. By introducing randomized masking patterns, the model can further predict missing regions based on contextual motion latents, thereby unifying motion generation and motion prediction within a single diffusion framework.

\subsection{Data Collection and World Model}

Inspired by the differentiable world model and multi-step autoregressive modeling framework proposed in SuperMimic \cite{liao2026supermimic}, this paper develops a motion-tracker-guided robot world model $f_\omega$ to characterize the robot's state transition dynamics during low-level policy execution in a physical environment. SuperMimic models state transitions conditioned on the current state $s_t$, action $a_t$, and physical parameters $\xi$. This paper further incorporates the reference motion window as an input to the world model. By modeling the coupling between the low-level control policy and robot dynamics, the world model enables more stable predictions of the robot's state evolution during motion tracking and provides differentiable execution feedback for optimizing the physical executability of generated motions.

Specifically, human motions are first retargeted to the G1 robot using GMR~\cite{araujo2026retargeting} to generate corresponding robot motion references. These references are then executed in the simulation environment \cite{todorov2012mujoco, makoviychuk2021isaac} using GRIT \cite{mrzuang2026grit}, a high-performance general-purpose motion controller. The robot state transition data collected during execution are recorded as supervision signals for world model training.

The world model takes as input an 11-frame sequence of consecutive robot states $s_{t-10:t}$, the corresponding actions $a_t$, and a 14-frame reference motion window $g_{t:t+13}$. It predicts the state increment $\Delta s_t$ in the robot's body frame, which is then analytically integrated to obtain the next robot state $\hat s_{t+1}$. Training uses $k=32$ autoregressive steps. Each rollout is initialized with a sequence of recorded simulation states, after which the historical state window is recursively updated using the predicted states. The training pipeline is shown in Fig.~\ref{fig:3}. The training loss is defined as follows:

\begin{equation}\mathcal L_{\mathrm{WM}}(\omega)=\mathbb E_{\tau\sim\rho_D}\left[\frac1k\sum_{j=1}^k\|\hat s_j-s_j\|^2\right]\end{equation}
where $s_j$ and $\hat s_j$ denote the ground-truth state recorded and the world-model prediction, respectively. $D$ denotes the collected world-model training dataset, and $k$ is the number of autoregressive prediction steps.

\subsection{Motion Generation Optimization with Dynamics Feedback}

To improve the physical executability of generated motions on the robot, this paper jointly optimizes the motion generation model by incorporating the diffusion denoising objective, kinematic constraints, and robot closed-loop execution feedback.

The denoising network receives the noisy latent state ${z}_{t}$, diffusion step $t$, condition representation $c$, motion mask $M$, and observed contextual latents $z_0^{\mathrm{known}}$. It predicts the noise injected at forward step $t$. The noise prediction loss is then computed as follows \cite{ho2020denoising}:

\begin{equation}\mathcal L_d=\mathbb E_{z_0,t,\epsilon}\left[\|\epsilon-\epsilon_\theta(z_t,t,c,z_0^{\mathrm{known}},M)\|_2^2\right]\end{equation}

In addition, kinematic constraints are incorporated into the training objective, including joint-angle limits derived from the Unitree G1 robot and a motion-smoothness regularization term \cite{rempe2026kimodo}. Kinematic plausibility, however, does not guarantee stable execution on the robot. To address this limitation, the trained world model serves as a differentiable closed-loop execution prediction module for evaluating the physical executability of generated motions. The generator produces a latent sequence, which the motion decoder converts into a reference trajectory. Starting from the initial robot state, the model recursively predicts the state-transition trajectory executed under the tracking policy. To evaluate execution fidelity, we compute the physical execution loss between the predicted execution trajectory and the retargeted ground-truth motion paired with the input text or music in the training dataset. Gradients propagate through the differentiable execution model to the generator, encouraging motions compatible with the robot's closed-loop dynamics. The physical execution loss is defined as follows:

\begin{equation}\mathcal L_{\mathrm{phy}}=\mathbb E\left[\frac1N\sum_{i=0}^{N-1}\sum_{m=0}^{D-1}w_m\|\hat o_i^{(m)}-o_i^{(m)}\|_2^2\right]\end{equation}
where $N$ denotes the length of the motion sequence, and $D$ is the dimension of the robot state observation. The retargeted ground-truth and executed states are denoted by $\hat o_i$ and $o_i$, respectively. $w_m$ weights the individual state components. Furthermore, we introduce a time-varying weighting coefficient for the physical execution loss based on the diffusion timestep, defined as $\lambda_{\mathrm{phy}}^{(t)}=\bar\alpha_t$. The weight near $t\approx T$ is substantially smaller than that near $t\approx0$, reducing the influence of highly noisy motion estimates. A curriculum learning strategy is adopted to progressively incorporate the physical feedback loss, preventing execution constraints from dominating the learning process during early training. Furthermore, long-horizon autoregressive rollouts can exacerbate gradient instability, potentially leading to gradient explosion due to the accumulation of gradients over extended temporal horizons. To alleviate this issue, we employ truncated backpropagation through time (TBPTT), restricting gradient propagation through the differentiable dynamics model to a temporal window of 2.56 s. This strategy mitigates gradient instability while maintaining effective end-to-end gradient propagation, thereby improving training stability.

\subsection{Long-Horizon Motion Generation}

For long-horizon generation, we decompose a long instruction into a sequence of sub-instructions $P=\{p_i\}_{i=1}^{K}$ and generate their corresponding latent motion sequences $\{z_i\}_{i=1}^{K}$. However, independently generated motion segments may exhibit temporal discontinuities at their boundaries. To address this issue, we formulate transition generation as a masked motion completion task, conditioning the generation process on neighboring segments to synthesize smooth and temporally coherent transitions.

For neighboring latent motion segments ${z}_{i}$ and ${z}_{i+1}$, the motion mask corresponding to the transition segment can be represented as

\begin{equation}M=[\underbrace{0,\ldots,0}_{\mathrm{Known}},\underbrace{1,\ldots,1}_{\mathrm{Unknown}},\underbrace{0,\ldots,0}_{\mathrm{Known}}]\end{equation}

The two outer regions are assigned a mask value of zero, indicating the observed contextual motion, while the central region is assigned a mask value of one, representing the transition segment to be generated. After all transition segments have been generated, they are concatenated with the original motion segments along the temporal dimension to form a continuous motion sequence.

\begin{equation}Z^{\mathrm{long}}=z_1\oplus z_{1\to2}^{\mathrm{trans}}\oplus z_2\oplus\cdots\oplus z_K\end{equation}
where $\oplus$ denotes concatenation along the temporal dimension, and $z_{1\to2}^{\mathrm{trans}}$ denotes the transition between neighboring motion segments.

\section{Experiments}

We use the Unitree G1 as the experimental platform and evaluate the proposed method in simulation and on a physical robot. Experiments cover text-to-motion and music-to-dance generation, assessing both motion generation performance and robot execution performance.

\subsection{Experimental Setup}

\standalonesubsubsection{Datasets:}

\textbf{Text-to-motion:} The HumanML3D dataset \cite{guo2022generating} is used for text-to-motion experiments. It contains approximately 28,000 3D human motion sequences, each with an average duration of 7.1 s and three to four natural-language descriptions. Following the temporal intervals specified in the text annotations, valid motion clips are extracted from the original sequences. Clips shorter than 2 s and motions beyond the supported range of the motion-tracking model are excluded, including those involving nonplanar terrain or physically unrealizable contacts. For motion generation, a frozen CLIP ViT-B/32 encoder \cite{radford2021learning} extracts token-level semantic features from the text descriptions, providing conditioning information for the generation model.

\textbf{Music-to-dance:} Music-to-dance generation is evaluated using the combined AIST++ \cite{li2021ai} and FineDance \cite{li2023finedance} datasets. AIST++ comprises 1,408 3D dance motion sequences spanning multiple dance styles, while FineDance provides longer, high-quality motion-capture sequences with greater stylistic diversity. During generator training, multilevel music features extracted from the corresponding audio signals are used as conditioning inputs to guide motion generation.

\subsubsection{Evaluation Metrics}

We evaluate the proposed method along four dimensions.

\textbf{Motion quality and diversity:} The morphological differences between humanoid robots and the SMPL human body model make human-skeleton-based evaluation encoders unsuitable for directly evaluating robot motions. To address this issue, a G1-specific text--motion alignment model \cite{petrovich2023tmr} is trained using GMR-retargeted motions and their corresponding text annotations. The resulting motion features are then used to calculate FID and DIV \cite{siyao2022bailando}, which quantify the distributional discrepancy between generated and reference motions and the diversity of generated motions, respectively. For music-to-dance generation, we follow \cite{onuma2008fmdistance} and compute FID and DIV using handcrafted kinetic features, including joint velocities and accelerations, to assess the quality and diversity of generated dance motions.

\textbf{Condition consistency:} For text-to-motion generation, R-Precision and MultiModal Distance measure semantic alignment between generated motions and text descriptions \cite{guo2022generating}. For music-to-dance generation, Beat Alignment Score (BAS) \cite{li2021ai} measures alignment between motion beats and musical beats.

\textbf{World-model prediction and robot execution:} World-model prediction accuracy is quantified by the mean squared error (MSE) between autoregressive predictions and the corresponding ground-truth states recorded from the physics simulator. Robot execution performance is assessed using four metrics: Succ, $E_{\mathrm{mgrp}}$, $E_{\mathrm{mgro}}$, and $E_{\mathrm{mpjpe}}$, which measure execution success rate, global root-position tracking error, global root-orientation tracking error, and mean root-relative joint position tracking error, respectively.

\textbf{Long-horizon generation:} Long-horizon motion sequences are constructed by decomposing tasks into local motion segments and generating transitions to connect adjacent segments. Transition FID and Transition Diversity are employed to evaluate the distributional consistency and diversity of the generated transitions, respectively. In addition, Peak Jerk \cite{barquero2024seamless} is used to quantify motion smoothness during transitions.

\standalonesubsubsection{Baselines:}

\textbf{AR-based Diffusion:} An autoregressive latent-space diffusion method for condition-driven motion generation. It generates short-horizon future motion segments autoregressively, conditioned on historical motions and the current instruction.

\textbf{PriorMDM:} A DDPM-based conditional motion generation method that enables long-horizon motion synthesis through segmented motion generation and transition refinement between consecutive segments. In this work, its diffusion framework is adapted to the humanoid robot motion space, where conditional diffusion modeling is performed directly on the robot's whole-body motion representation. \cite{shafir2024human}

\textbf{w.o. Physical Guidance:} Robot execution feedback is removed, while training retains the standard diffusion objective and kinematic constraints. This ablation evaluates the contribution of physical guidance to the physical executability of generated motions and robot tracking performance.

\textbf{w.o. Latent Mask:} Joint training of the motion mask and diffusion model is removed, retaining only conventional conditional diffusion-based generation. This ablation evaluates the contribution of mask-based modeling to motion transition generation and long-horizon motion synthesis.

\begin{table}[!htbp]
\caption{Text-to-motion generation compared with baseline methods. $\rightarrow$ indicates that a smaller deviation from the dataset reference is better.}\label{tab:1}
\centering\fontsize{7}{8.4}\selectfont
\setlength{\tabcolsep}{3pt}
\begin{tabular*}{\linewidth}{@{\extracolsep{\fill}}lcccc@{}}\toprule
\multirow{2}{*}{Methods} & \shortstack{Motion\\Quality} & \shortstack{Motion\\Diversity} & \multicolumn{2}{c}{\shortstack{Condition--Motion\\Alignment}} \\
\cmidrule(lr){2-2}\cmidrule(lr){3-3}\cmidrule(lr){4-5}
 & FID$\downarrow$ & Div$\rightarrow$ & R-Precision$\uparrow$ & MM-dist$\downarrow$ \\
\midrule
Dataset & 0.00 & 4.837 & 0.758 & 3.452 \\
\midrule
AR-based Diffusion & 1.457 & \textbf{4.923} & 0.743 & 3.561 \\
PriorMDM & 0.562 & 5.002 & 0.805 & 3.421 \\
RoboMo & \textbf{0.561} & 4.957 & \textbf{0.829} & \textbf{3.404} \\
\bottomrule\end{tabular*}
\end{table}

\subsection{Text-to-Motion Evaluation}

\subsubsection{Motion Generation Performance}

\begin{figure}[!htbp]
\centering
\includegraphics[width=\linewidth]{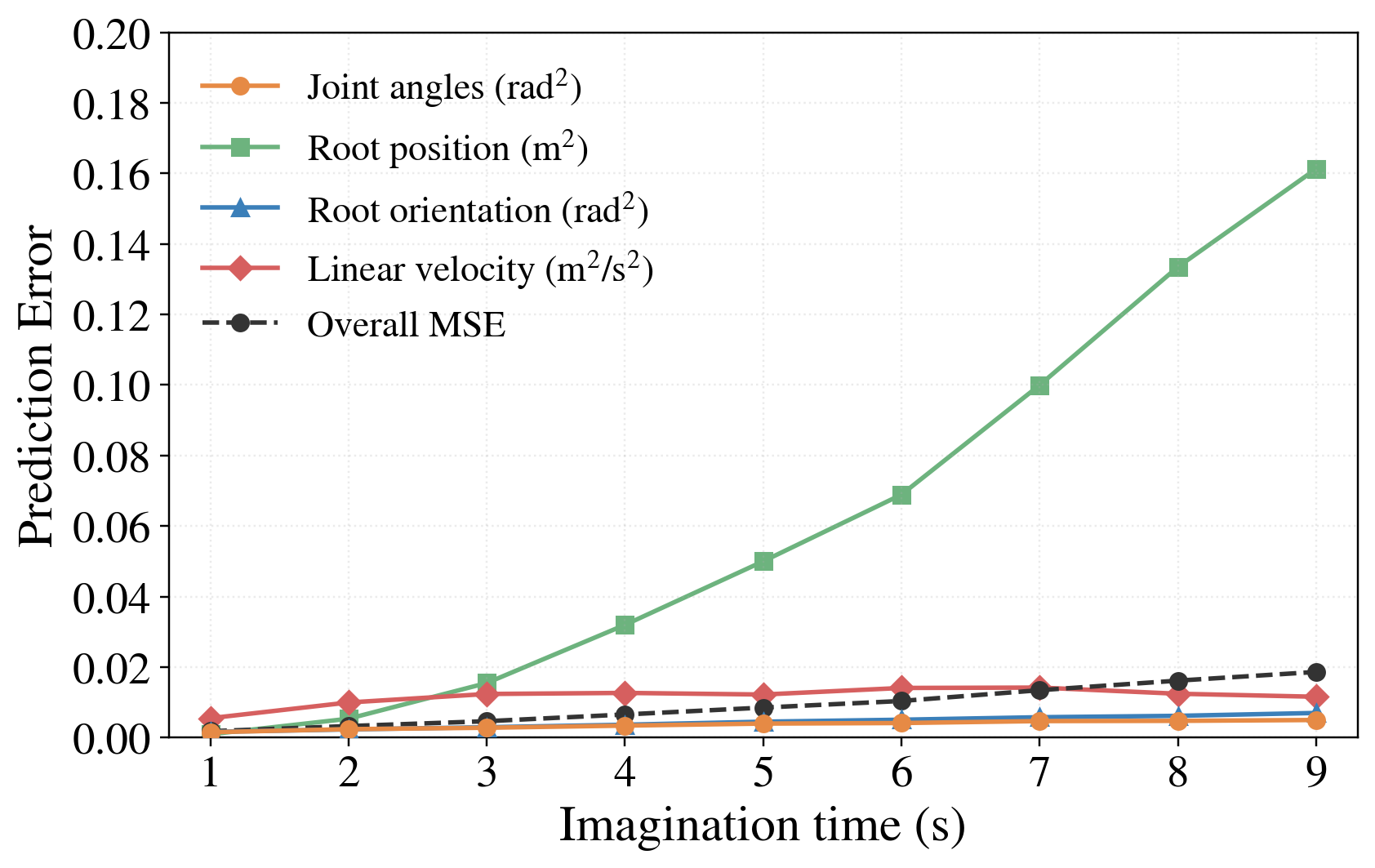}
\caption{State prediction errors during autoregressive world-model rollouts for the text-to-motion task.}\label{fig:5}
\end{figure}

\begin{figure*}[!tp]
\centering
\includegraphics[width=\linewidth]{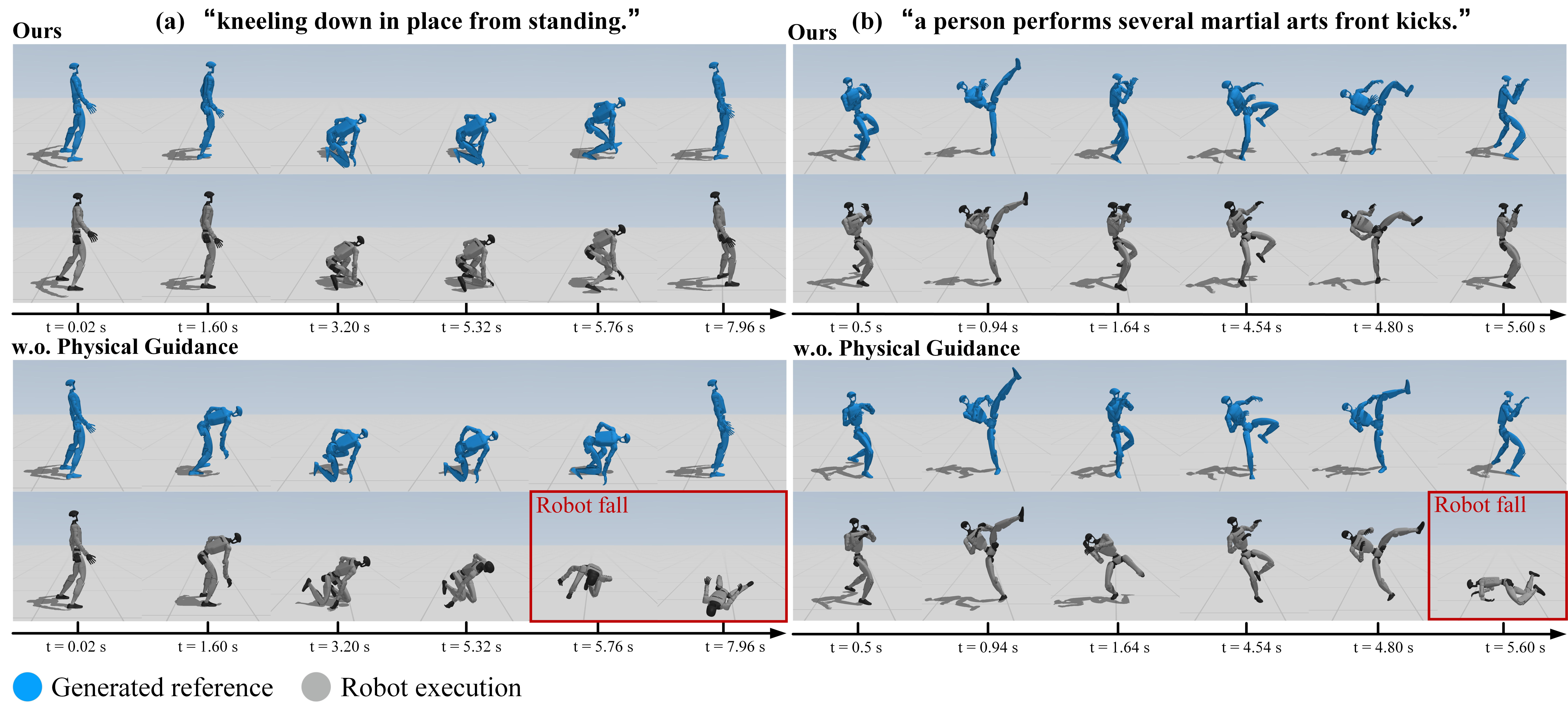}
\caption{Visualization of Robot Execution Performance for Text-Conditioned Motions Generated by Different Methods.}\label{fig:4}
\end{figure*}

To evaluate the motion generation performance of RoboMo on the text-to-motion task, we conduct comparative and ablation experiments, providing a comprehensive assessment in terms of motion quality, diversity, and text-motion semantic alignment. The dataset is strictly divided into training and test sets, ensuring that test samples remain unseen during training and enabling an unbiased evaluation of the model's generation capabilities. Quantitative results are reported in Table~\ref{tab:1}. Compared with existing baseline methods, RoboMo achieves competitive performance across multiple evaluation metrics. Specifically, RoboMo achieves a lower FID score, indicating that its generated motions are closer to the reference data distribution, with fewer motion artifacts and unnatural patterns commonly observed in generative models. The Diversity results further show that, despite incorporating dynamics-level constraints, RoboMo maintains a level of motion diversity comparable to that of the ground-truth data, rather than collapsing to a limited set of frequently occurring motion patterns. Furthermore, the improvement in R-Precision demonstrates RoboMo's ability to effectively capture text semantics and generate motion sequences that are more consistent with the input descriptions.

\begin{table*}[!tp]
\caption{Text-conditioned motion tracking performance.}\label{tab:2}
\centering\fontsize{7}{8.4}\selectfont
\setlength{\tabcolsep}{3pt}
\begin{tabular*}{\linewidth}{@{\extracolsep{\fill}}lcccccccc@{}}\toprule
\multirow{2}{*}{Methods} & \multicolumn{4}{c}{Isaac Gym} & \multicolumn{4}{c}{MuJoCo} \\
\cmidrule(lr){2-5}\cmidrule(lr){6-9}
 & Succ$\uparrow$ & $E_{\mathrm{mgrp}}$($\downarrow$,mm)  & $E_{\mathrm{mgro}}$($\downarrow$,rad)  & $E_{\mathrm{mpjpe}}$($\downarrow$,mm) & Succ$\uparrow$ & $E_{\mathrm{mgrp}}$($\downarrow$,mm)  & $E_{\mathrm{mgro}}$($\downarrow$,rad) & $E_{\mathrm{mpjpe}}$($\downarrow$,mm) \\
\midrule
AR-based Diffusion & 92.80\% & 364.93 & 0.19 & 39.59 & 93.22\% & 360.93 & 0.19 & 40.08 \\
PriorMDM & 94.89\% & 317.08 & 0.19 & 39.94 & 95.39\% & 303.18 & 0.18 & 38.76 \\
w.o. Physical Guidance & 95.14\% & 312.62 & 0.18 & 37.77 & 95.90\% & 283.69 & 0.17 & 36.36 \\
RoboMo & \textbf{99.16\%} & \textbf{213.44} & \textbf{0.16} & \textbf{35.00} & \textbf{98.91\%} & \textbf{214.51} & \textbf{0.15} & \textbf{33.34} \\
\bottomrule\end{tabular*}
\vspace{6pt}
\end{table*}

\begin{figure*}[!tp]
\centering
\includegraphics[width=\linewidth]{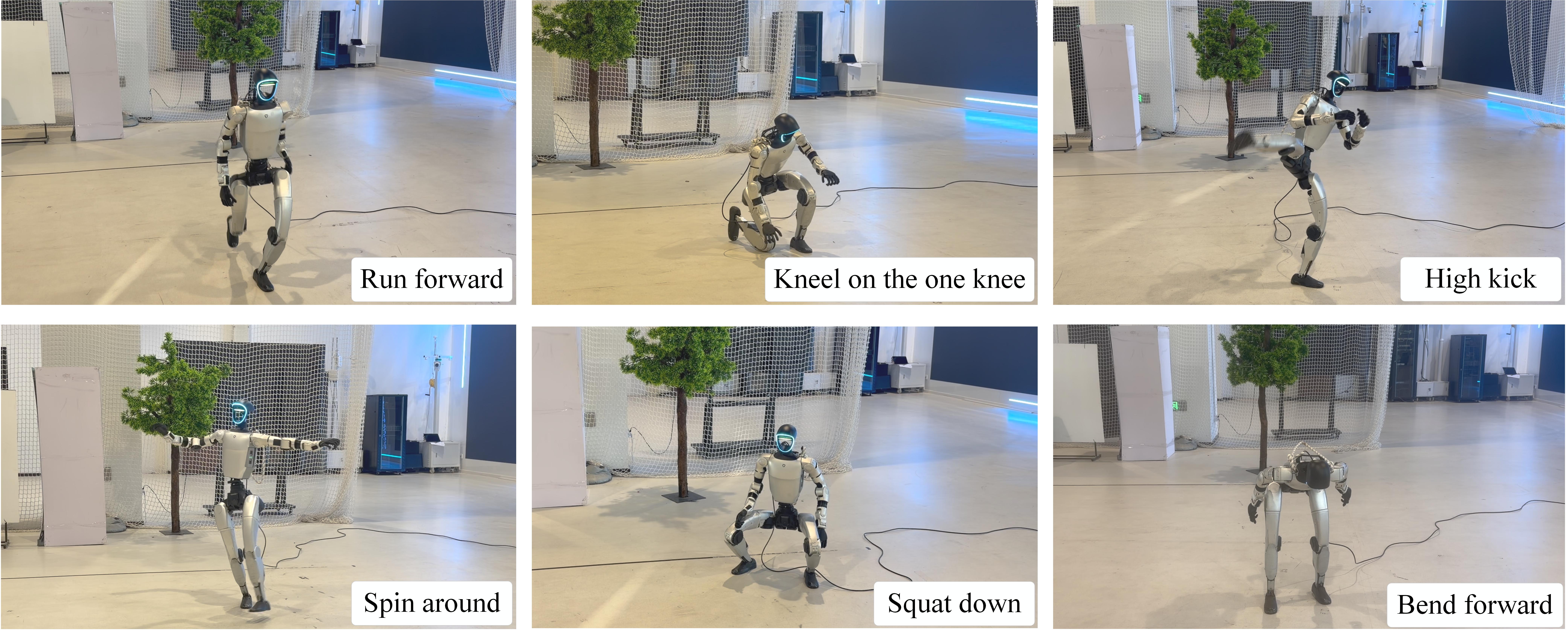}
\caption{Real-robot execution under text conditioning.}\label{fig:6}
\end{figure*}

\begin{figure}[!htbp]
\centering
\includegraphics[width=\linewidth]{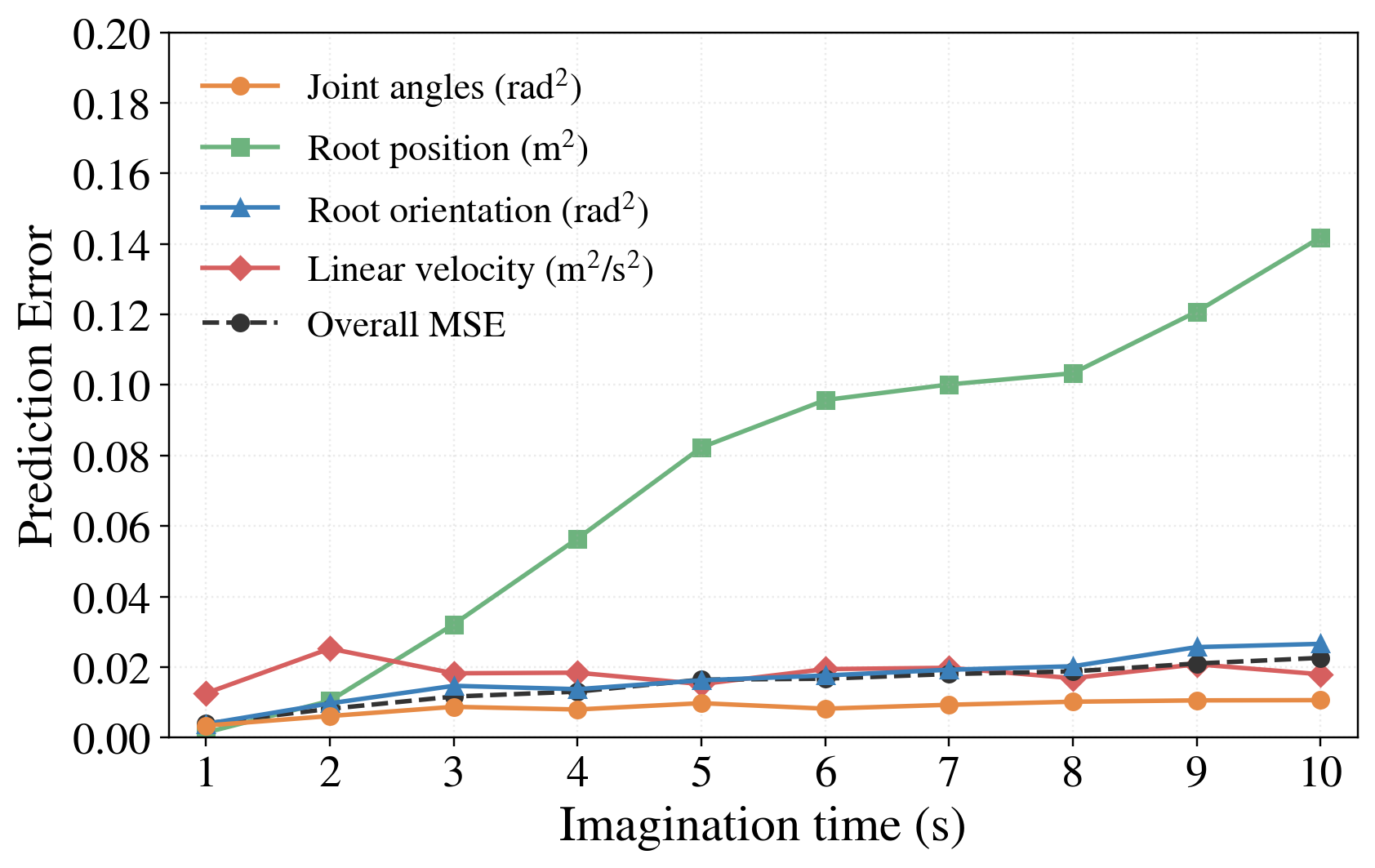}
\caption{State prediction errors during autoregressive world-model rollouts for music-conditioned motions.}\label{fig:8}
\end{figure}

\begin{figure*}[!tp]
\centering
\includegraphics[width=\linewidth]{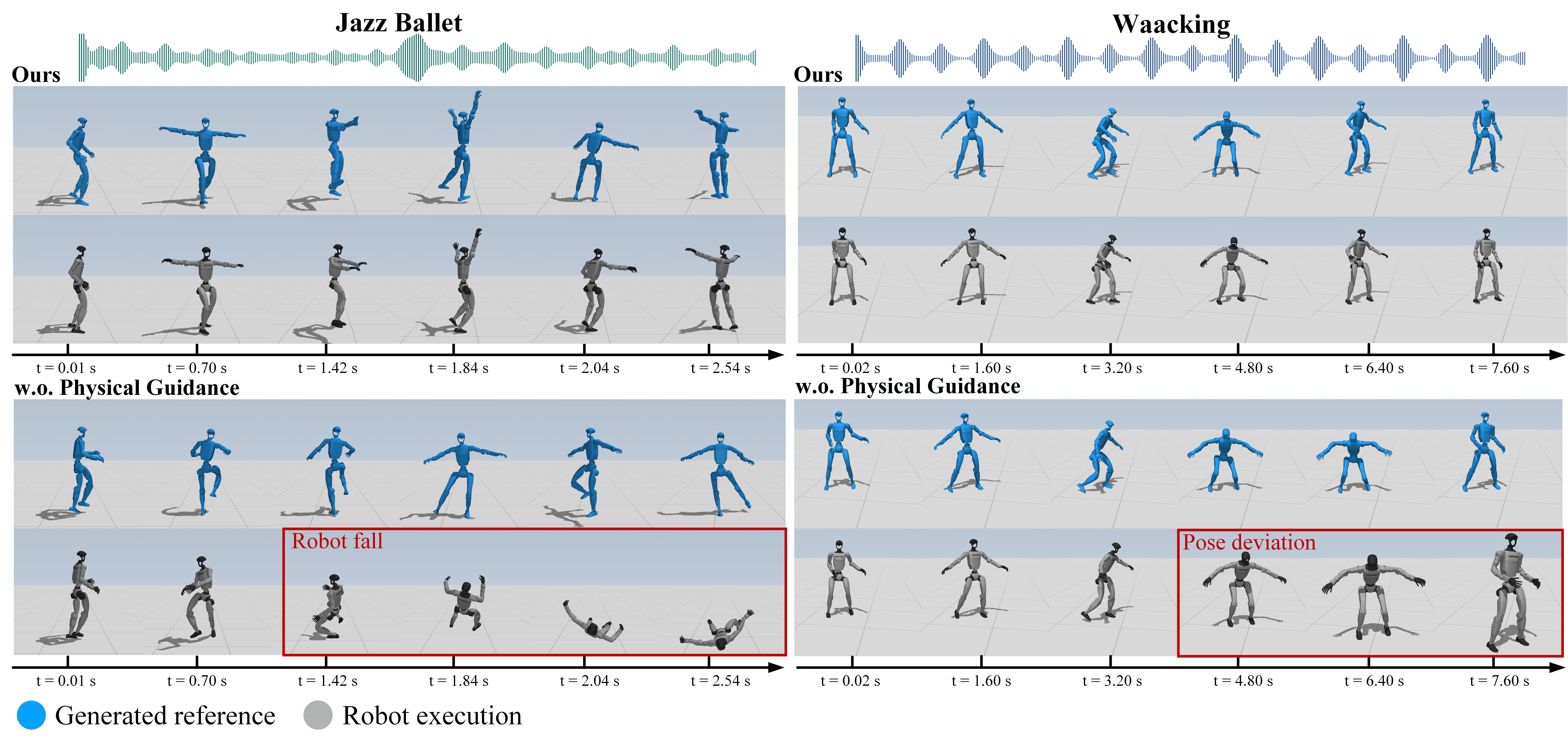}
\caption{Visualization of Robot Execution Performance for Music-Conditioned Motions Generated by Different Methods.}\label{fig:7}
\end{figure*}

\begin{figure*}[!tp]
\centering
\includegraphics[width=\linewidth]{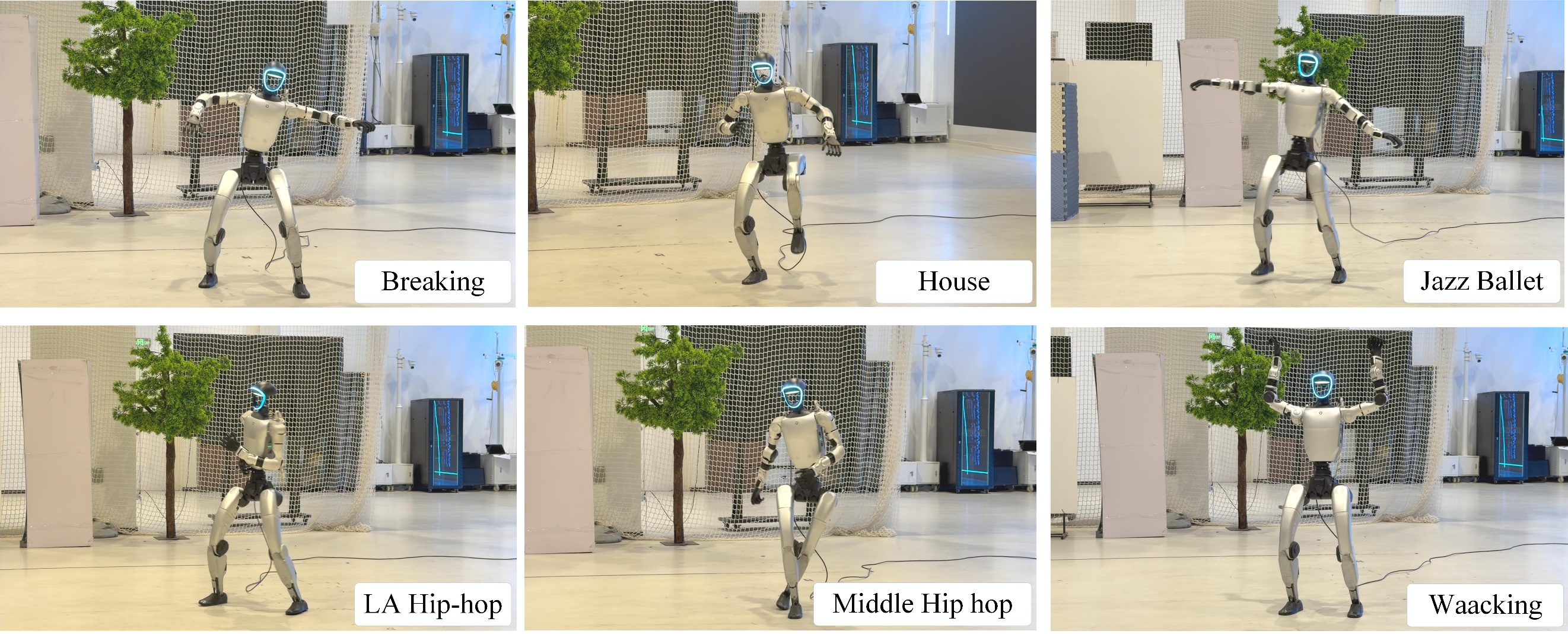}
\caption{Real-robot execution under music conditioning.}\label{fig:9}
\end{figure*}

\begin{figure*}[!tp]
\centering
\includegraphics[width=\linewidth]{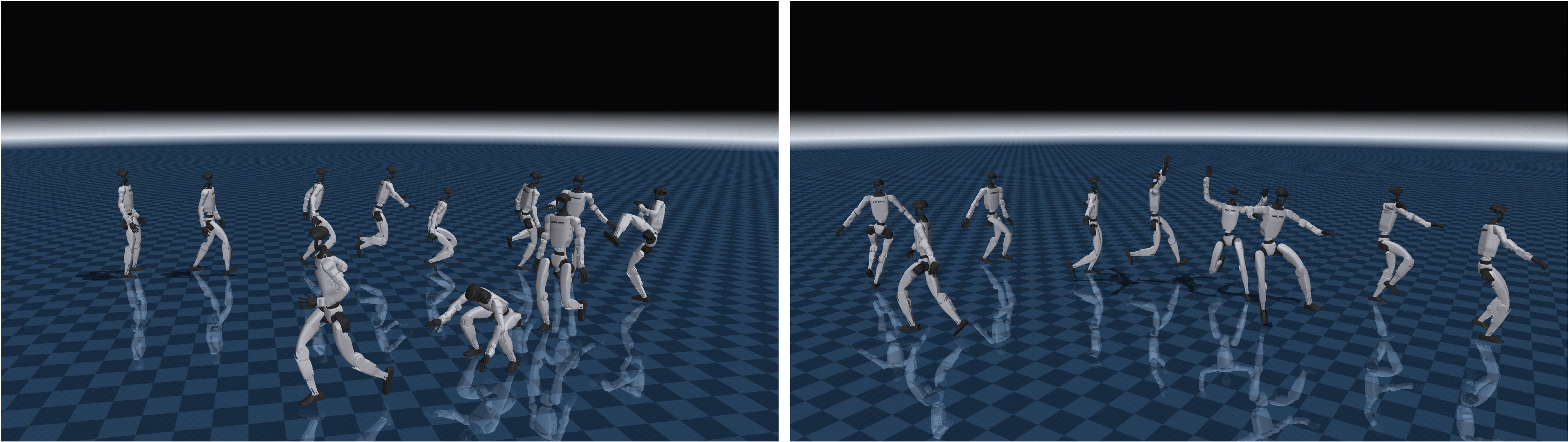}
\caption{Examples of long-horizon whole-body motions generated and executed under text and music conditions: (a) text-driven motions; (b) music-driven dances.}\label{fig:10}
\end{figure*}

\subsubsection{Physical Executability}

The dynamics prediction accuracy of the proposed world model is first evaluated across different rollout horizons. Specifically, the mean squared error (MSE) between autoregressively predicted states and the corresponding ground-truth states recorded in the physics simulator is computed. As shown in Fig.~\ref{fig:5}, the overall prediction error remains below 0.019 as the prediction horizon increases. These results demonstrate that the world model accurately captures robot state transitions under the control of the motion-tracking policy, providing a reliable predictive foundation for subsequent execution-feedback-based motion generation optimization.

Building on the above results, further comparative experiments are conducted to evaluate the effectiveness of the proposed method in improving the physical executability of generated motions. Motion references generated by different methods are fed into the same general-purpose behavior foundation model GRIT \cite{mrzuang2026grit} for execution evaluation. As shown in Fig.~\ref{fig:4}, two representative motion instructions involving demanding whole-body coordination and dynamic balance are selected for visualization: a standing-to-kneeling transition and consecutive martial arts kicks. RoboMo enables stable robot motion tracking, whereas methods without physical guidance exhibit execution instability despite generating visually plausible motions. Table~\ref{tab:2} compares execution performance across whole-body tasks. RoboMo achieves higher execution success rates and lower state tracking errors, demonstrating the effectiveness of execution-feedback optimization in aligning generated motions with robot dynamics.

\subsubsection{Real-World Deployment}

To further evaluate the effectiveness of RoboMo on a physical robot platform, the proposed text-to-motion framework is deployed on a Unitree G1 humanoid robot for real-world experiments. Given different text instructions, RoboMo generates semantically consistent whole-body motions and drives the robot to execute the corresponding actions. As shown in Fig.~\ref{fig:6}, the Unitree G1 performs a diverse range of whole-body movements, including running, arm swinging, jumping, turning,  backward walking, challenging kicks, and squatting, while maintaining postural stability and motion coordination throughout execution.

\begin{table}[!htbp]
\caption{Music-to-dance generation compared with baseline methods.}\label{tab:3}
\centering\fontsize{6.5}{7.8}\selectfont
\setlength{\tabcolsep}{3pt}
\begin{tabular*}{\linewidth}{@{\extracolsep{\fill}}lccc@{}}\toprule
\multirow{2}{*}{Methods} & \shortstack{Motion\\Quality} & \shortstack{Motion\\Diversity} & \shortstack{Condition--Motion\\Alignment} \\
\cmidrule(lr){2-2}\cmidrule(lr){3-3}\cmidrule(lr){4-4}
 & FID$\downarrow$ & Div$\rightarrow$ & BAS$\uparrow$ \\
\midrule
Dataset & 0.000 & 7.603 & 0.241 \\
\midrule
AR-based Diffusion & 184.826 & 13.462 & \textbf{0.237} \\
PriorMDM & 43.730 & 8.285 & 0.220 \\
RoboMo & \textbf{34.065} & \textbf{7.882} & 0.221 \\
\bottomrule\end{tabular*}
\end{table}

\subsection{Music-to-Dance Generation}

\subsubsection{Motion Generation Performance}

To evaluate RoboMo on the music-to-dance task, comparisons are conducted against several representative methods in terms of motion quality, diversity, and beat alignment. The training and test sets are strictly separated to ensure an unbiased evaluation. Table~\ref{tab:3} shows that RoboMo generates natural and diverse dance motions, achieving favorable results across multiple evaluation metrics. The improved motion-quality scores indicate that the generated motions more closely match the reference dance distribution in terms of kinematic structure and overall dynamics. The DIV score is closer to the dataset reference than those of the baseline methods, indicating that RoboMo preserves motion diversity under different music conditions. The BAS score is slightly higher than that of PriorMDM but lower than that of AR-based Diffusion. In contrast, autoregressive methods generate successive motion segments based on previously generated motion history. Their limited temporal modeling capacity and contextual range can lead to error accumulation over long sequences, compromising global motion coordination and synchronization with music.

\subsubsection{Physical Executability}

\begin{table*}[!tp]
\caption{Music-conditioned motion tracking performance.}\label{tab:4}
\centering\fontsize{7}{8.4}\selectfont
\setlength{\tabcolsep}{3pt}
\begin{tabular*}{\linewidth}{@{\extracolsep{\fill}}lcccccccc@{}}\toprule
\multirow{2}{*}{Methods} & \multicolumn{4}{c}{Isaac Gym} & \multicolumn{4}{c}{MuJoCo} \\
\cmidrule(lr){2-5}\cmidrule(lr){6-9}
 & Succ$\uparrow$ & $E_{\mathrm{mgrp}}$($\downarrow$, mm)  & $E_{\mathrm{mgro}}$($\downarrow$, rad)  & $E_{\mathrm{mpjpe}}$($\downarrow$, mm) & Succ$\uparrow$ & $E_{\mathrm{mgrp}}$($\downarrow$, mm)  & $E_{\mathrm{mgro}}$($\downarrow$, rad) & $E_{\mathrm{mpjpe}}$($\downarrow$, mm) \\
\midrule
AR-based Diffusion & 40.54\% & 1540.33 & 0.72 & 172.66 & 44.14\% & 1294.10 & 0.70 & 165.45 \\
PriorMDM & 87.39\% & 601.51 & 0.31 & 70.74 & 85.59\% & 617.46 & \textbf{0.26} & 62.36 \\
w.o. Physical Guidance & 88.29\% & 599.25 & 0.35 & 85.03 & 84.69\% & 633.80 & 0.34 & 82.20 \\
RoboMo & \textbf{92.79\%} & \textbf{479.59} & \textbf{0.26} & \textbf{57.22} & \textbf{91.89\%} & \textbf{489.34} & \textbf{0.26} & \textbf{58.63} \\
\bottomrule\end{tabular*}
\end{table*}

The long-horizon state prediction performance of the proposed world model is evaluated on music-driven dance motions. As shown in Fig.~\ref{fig:8}, despite the high dynamic complexity and diverse motion styles of dance movements, the world model effectively captures the temporal evolution of the robot's whole-body states, maintaining an MSE below 0.023 throughout the predicted sequences. These results demonstrate the model's effectiveness in capturing the dynamics of complex whole-body motions.

To evaluate the physical executability of generated dance motions, sequences produced by different methods are executed using the same low-level control policy \cite{mrzuang2026grit} in physical simulation. As shown in Fig.~\ref{fig:7}, RoboMo enables more stable execution of highly dynamic dance motions, effectively reducing balance loss compared with the model without physical guidance.

Table~\ref{tab:4} further provides a quantitative comparison of the robot execution performance across different methods. The results show that RoboMo achieves lower joint tracking errors and higher execution success rates across both evaluated simulators. These findings demonstrate the effectiveness of the proposed robot dynamics feedback optimization method.

\subsubsection{Real-World Deployment}

\begin{table}[!htbp]
\caption{Quantitative evaluation of transition motions.}\label{tab:5}
\centering\fontsize{7}{8.4}\selectfont
\setlength{\tabcolsep}{2pt}
\begin{tabular*}{\linewidth}{@{\extracolsep{\fill}}lcccccc@{}}\toprule
\multirow{2}{*}{Methods} & \multicolumn{3}{c}{Text-to-Motion} & \multicolumn{3}{c}{Music-to-Dance} \\
\cmidrule(lr){2-4}\cmidrule(lr){5-7}
 & FID$\downarrow$ & DIV$\rightarrow$ & Peak Jerk$\rightarrow$ & FIDk$\downarrow$ & DIV$\rightarrow$ & Peak Jerk$\rightarrow$ \\
\midrule
Dataset GT & 0.000 & 2.908 & 0.092 & 0.000 & 6.796 & 0.421 \\
\midrule
PriorMDM & 0.368 & 2.611 & 0.084 & 17.239 & 4.703 & \textbf{0.468} \\
w. Lerp & 0.525 & 2.560 & 0.067 & 31.398 & 3.702 & 0.204 \\
RoboMo & \textbf{0.287} & \textbf{2.734} & \textbf{0.097} & \textbf{16.553} & \textbf{5.441} & 0.500 \\
\bottomrule\end{tabular*}
\end{table}

To evaluate RoboMo's dance generation and control capabilities, the proposed framework is deployed on the Unitree G1 humanoid robot. Unseen music samples are selected to assess the model's generalization ability. As shown in Fig.~\ref{fig:9}, RoboMo generates diverse whole-body dance motions across various musical styles, such as Hip-hop, House, and Breaking. Even during dance sequences involving large-amplitude limb movements and rapid footwork transitions, the robot maintains stable postural control and coordinated movements.

\subsection{Long-Horizon Motion Generation}

Long motion instructions are decomposed into multiple sub-instructions, each of which is used to generate a corresponding local motion segment. Context-conditioned completion is then applied to generate transitions between adjacent segments, forming continuous long-horizon motion sequences (Fig.~\ref{fig:10}). To evaluate transition quality, long-horizon sequences are constructed by randomly combining motion segments from the test set. Specifically, the system switches to the next motion segment at a randomly selected time after the current segment has lasted for more than 5 s, simulating diverse motion transitions during continuous generation. The evaluation window consists of a transition segment of 2 s and a motion context of 1 s on each side. As shown in Table~\ref{tab:5}, incorporating masked conditional motion completion substantially improves both the quality and diversity of transitions between adjacent motion segments. In contrast, linear interpolation (Lerp) produces smooth transitions but lacks the ability to model motion distributions, often resulting in unnatural movements. By explicitly incorporating motion masks and contextual information as conditioning inputs, RoboMo better captures temporal dependencies between adjacent segments, thereby improving transition naturalness and diversity.

\FloatBarrier
\section{Conclusion}

This paper presents RoboMo, a condition-driven whole-body motion generation and control framework for humanoid robots. The framework employs a latent-space conditional diffusion model and introduces a motion masking mechanism to unify motion generation and transition completion between motion segments. Building on this, semantic decomposition breaks down long-horizon motion generation into multiple local motion segments, while context-conditioned generation produces natural and coherent transitions between them. To improve physical executability, a differentiable world model is employed to perform imagined tracking of generated motions, with execution feedback used to physically optimize the motion generator. Systematic experiments on text-to-motion and music-to-dance tasks demonstrate that RoboMo significantly improves motion tracking accuracy and execution stability under the low-level control policy while generating high-quality and diverse motions. Notably, these improvements are achieved without task-specific reinforcement learning post-training. Instead, RoboMo establishes an effective connection between the high-level motion generator and the low-level controller, providing a viable system-level solution for autonomous and reliable whole-body motion control of humanoid robots.

\bibliographystyle{IEEEtranTIE}

\bibliography{references}

@article{gu2026humanoid,
  title={Humanoid locomotion and manipulation: Current progress and challenges in control, planning, and learning},
  author={Gu, Zhaoyuan and Li, Junheng and Shen, Wenlan and Yu, Wenhao and Xie, Zhaoming and McCrory, Stephen and Cheng, Xianyi and Shamsah, Abdulaziz and Griffin, Robert and Liu, C Karen and others},
  journal={IEEE/ASME Transactions on Mechatronics},
  volume={31},
  number={2},
  pages={2300--2330},
  year={2026},
  publisher={IEEE}
}

@article{aljalbout2025reality,
  title={The reality gap in robotics: Challenges, solutions, and best practices},
  author={Aljalbout, Elie and Xing, Jiaxu and Romero, Angel and Akinola, Iretiayo and Garrett, Caelan Reed and Heiden, Eric and Gupta, Abhishek and Hermans, Tucker and Narang, Yashraj and Fox, Dieter and others},
  journal={Annual Review of Control, Robotics, and Autonomous Systems},
  volume={9},
  year={2025},
  publisher={Annual Reviews}
}

@article{zhong2022differentiable,
  title={Differentiable physics simulations with contacts: Do they have correct gradients wrt position, velocity and control?},
  author={Zhong, Yaofeng Desmond and Han, Jiequn and Brikis, Georgia Olympia},
  journal={arXiv preprint arXiv:2207.05060},
  year={2022}
}

@article{shu2026same,
  title={Same Physics, Different Gradients: A State-of-the-Art Report on Differentiable Physics Simulation},
  author={Shu, Lei and Huang, Zizhou and Chen, Yunuo and Li, Yifei and Du, Tao and Li, Minchen and Stuyck, Tuur and Macklin, Miles and Wu, Kui and Zhu, Bo and others},
  journal={arXiv preprint arXiv:2611.12162},
  year={2026}
}

@article{he2025asap,
  title={Asap: Aligning simulation and real-world physics for learning agile humanoid whole-body skills},
  author={He, Tairan and Gao, Jiawei and Xiao, Wenli and Zhang, Yuanhang and Wang, Zi and Wang, Jiashun and Luo, Zhengyi and He, Guanqi and Sobanbab, Nikhil and Pan, Chaoyi and others},
  journal={arXiv preprint arXiv:2502.01143},
  year={2025}
}

@article{liao2026beyondmimic,
  title={Beyondmimic: From motion tracking to versatile humanoid control via guided diffusion},
  author={Liao, Qiayuan and Truong, Takara E and Huang, Xiaoyu and Gao, Yuman and Tevet, Guy and Sreenath, Koushil and Liu, C Karen},
  journal={Science Robotics},
  volume={11},
  number={117},
  pages={eadx8924},
  year={2026},
  publisher={American Association for the Advancement of Science}
}

@article{chen2025gmt,
  title={Gmt: General motion tracking for humanoid whole-body control},
  author={Chen, Zixuan and Ji, Mazeyu and Cheng, Xuxin and Peng, Xuanbin and Peng, Xue Bin and Wang, Xiaolong},
  journal={arXiv preprint arXiv:2506.14770},
  year={2025}
}

@inproceedings{zhang2026track,
  title={Track any motions under any disturbances},
  author={Zhang, Zhikai and Guo, Jun and Chen, Chao and Wang, Jilong and Lin, Chenghuai and Lian, Yunrui and Xue, Han and Wang, Zhenrong and Liu, Maoqi and Lyu, Jiangran and others},
  booktitle={2026 IEEE International Conference on Robotics and Automation (ICRA)},
  pages={17533--17540},
  year={2026},
  organization={IEEE}
}

@article{luo2026sonic,
  title={Sonic: Supersizing motion tracking for natural humanoid whole-body control},
  author={Luo, Zhengyi and Yuan, Ye and Wang, Tingwu and Li, Chenran and Casta{\~n}eda, Fernando and Chen, Sirui and Cao, Zi-Ang and Li, Jiefeng and Minor, David and Ben, Qingwei and others},
  journal={Science Robotics},
  volume={11},
  number={117},
  pages={eaed4592},
  year={2026},
  publisher={American Association for the Advancement of Science}
}

@inproceedings{li2026bfm,
  title={Bfm-zero: A promptable behavioral foundation model for humanoid control using unsupervised reinforcement learning},
  author={Li, Yitang and Luo, Zhengyi and Zhang, Tonghe and Dai, Cunxi and Kanervisto, Anssi and Tirinzoni, Andrea and Weng, Haoyang and Kitani, Kris and Guzek, Mateusz and Touati, Ahmed and others},
  booktitle={International Conference on Learning Representations},
  volume={2026},
  pages={79697--79725},
  year={2026}
}

@article{chen2026holomotion,
  title={Holomotion-1 technical report},
  author={Chen, Maiyue and Wang, Kaihui and Zhang, Bo and Ma, Xihan and Yang, Zhiyuan and Ren, Yi and Huang, Qijun and Zhu, Zihao and Wang, Yucheng and Su, Zhizhong},
  journal={arXiv preprint arXiv:2605.15336},
  year={2026}
}

@article{sartore2026towards,
  title={Towards shared embodied intelligence in humanoid robots through optimization, development and testing of the human-aware ergoCub robot},
  author={Sartore, Carlotta and Elobaid, Mohamed and Rapetti, Lorenzo and Romualdi, Giulio and Dafarra, Stefano and Piga, Nicola A and Sorrentino, Ines and Viceconte, Paolo Maria and Traversaro, Silvio and Pattacini, Ugo and others},
  journal={Nature Machine Intelligence},
  pages={1--17},
  year={2026},
  publisher={Nature Publishing Group UK, London}
}

@inproceedings{zhang2023generating,
  title={Generating human motion from textual descriptions with discrete representations},
  author={Zhang, Jianrong and Zhang, Yangsong and Cun, Xiaodong and Zhang, Yong and Zhao, Hongwei and Lu, Hongtao and Shen, Xi and Shan, Ying},
  booktitle={Proceedings of the IEEE/CVF conference on computer vision and pattern recognition},
  pages={14730--14740},
  year={2023}
}

@article{tevet2022human,
  title={Human motion diffusion model},
  author={Tevet, Guy and Raab, Sigal and Gordon, Brian and Shafir, Yonatan and Cohen-Or, Daniel and Bermano, Amit H},
  journal={arXiv preprint arXiv:2209.14916},
  year={2022}
}

@inproceedings{zhou2023ude,
  title={Ude: A unified driving engine for human motion generation},
  author={Zhou, Zixiang and Wang, Baoyuan},
  booktitle={2023 IEEE/CVF Conference on Computer Vision and Pattern Recognition (CVPR)},
  pages={5632--5641},
  year={2023},
  organization={IEEE}
}

@article{xie2026textop,
  title={Textop: Real-time interactive text-driven humanoid robot motion generation and control},
  author={Xie, Weiji and Zheng, Jiakun and Han, Jinrui and Shi, Jiyuan and Zhang, Weinan and Bai, Chenjia and Li, Xuelong},
  journal={arXiv preprint arXiv:2602.07439},
  year={2026}
}

@article{huang2026omg,
  title={OMG: Omni-Modal Motion Generation for Generalist Humanoid Control},
  author={Huang, Siqiao and Lee, Kun-Ying and Qiao, Dongming and He, Guanqi and Wang, Zhenyu and Li, Yitang and Zhu, Shaoting and Zhao, Hang},
  journal={arXiv preprint arXiv:2606.10340},
  year={2026}
}

@article{rempe2026kimodo,
  title={Kimodo: Scaling controllable human motion generation},
  author={Rempe, Davis and Petrovich, Mathis and Yuan, Ye and Zhang, Haotian and Peng, Xue Bin and Jiang, Yifeng and Wang, Tingwu and Iqbal, Umar and Minor, David and de Ruyter, Michael and others},
  journal={arXiv preprint arXiv:2603.15546},
  year={2026}
}

@inproceedings{radford2021learning,
  title={Learning transferable visual models from natural language supervision},
  author={Radford, Alec and Kim, Jong Wook and Hallacy, Chris and Ramesh, Aditya and Goh, Gabriel and Agarwal, Sandhini and Sastry, Girish and Askell, Amanda and Mishkin, Pamela and Clark, Jack and others},
  booktitle={International conference on machine learning},
  pages={8748--8763},
  year={2021},
  organization={PmLR}
}

@inproceedings{bhattacharya2024danceanyway,
  title={Danceanyway: synthesizing beat-guided 3d dances with randomized temporal contrastive learning},
  author={Bhattacharya, Aneesh and Paranjape, Manas and Bhattacharya, Uttaran and Bera, Aniket},
  booktitle={Proceedings of the AAAI Conference on Artificial Intelligence},
  volume={38},
  number={2},
  pages={783--791},
  year={2024}
}

@article{starke2022deepphase,
  title={Deepphase: Periodic autoencoders for learning motion phase manifolds},
  author={Starke, Sebastian and Mason, Ian and Komura, Taku},
  journal={ACM Transactions on Graphics (ToG)},
  volume={41},
  number={4},
  pages={1--13},
  year={2022},
  publisher={ACM, New York, NY, USA}
}

@inproceedings{li2024walkthedog,
  title={Walkthedog: Cross-morphology motion alignment via phase manifolds},
  author={Li, Peizhuo and Starke, Sebastian and Ye, Yuting and Sorkine-Hornung, Olga},
  booktitle={ACM SIGGRAPH 2024 Conference Papers},
  pages={1--10},
  year={2024}
}

@inproceedings{chen2023executing,
  title={Executing your commands via motion diffusion in latent space},
  author={Chen, Xin and Jiang, Biao and Liu, Wen and Huang, Zilong and Fu, Bin and Chen, Tao and Yu, Gang},
  booktitle={2023 IEEE/CVF Conference on Computer Vision and Pattern Recognition (CVPR)},
  pages={18000--18010},
  year={2023},
  organization={IEEE}
}

@article{gu2026evolution,
  title={Evolution of humanoid locomotion control},
  author={Gu, Yan and Shi, Guanya and Shi, Fan and Chang, I-Chia and Wang, Yen-Jen and Cheng, Qilong and Olkin, Zachary and Lopez-Sanchez, Ivan and Feng, Yunchu and Zhang, Jian and others},
  journal={Science Robotics},
  volume={11},
  number={117},
  pages={eaed3973},
  year={2026},
  publisher={American Association for the Advancement of Science}
}

@article{lagomarsino2026intuitive,
  title={Intuitive programming, adaptive task planning, and dynamic role allocation in human--robot collaboration},
  author={Lagomarsino, Marta and Merlo, Elena and Pupa, Andrea and Birr, Timo and Krebs, Franziska and Secchi, Cristian and Asfour, Tamim and Ajoudani, Arash},
  journal={Annual review of control, robotics, and autonomous systems},
  volume={9},
  number={1},
  pages={47--74},
  year={2026},
  publisher={Annual Reviews}
}

@article{ho2020denoising,
  title={Denoising diffusion probabilistic models},
  author={Ho, Jonathan and Jain, Ajay and Abbeel, Pieter},
  journal={Advances in neural information processing systems},
  volume={33},
  pages={6840--6851},
  year={2020}
}

@inproceedings{chen2023humanmac,
  title={Humanmac: Masked motion completion for human motion prediction},
  author={Chen, Ling-Hao and Zhang, Jiawei and Li, Yewen and Pang, Yiren and Xia, Xiaobo and Liu, Tongliang},
  booktitle={2023 IEEE/CVF International Conference on Computer Vision (ICCV)},
  pages={9510--9521},
  year={2023},
  organization={IEEE}
}

@article{liao2026supermimic,
  title={SuperMimic: Scaling humanoid whole-body control with one differentiable world model},
  author={Liao, Qiayuan and Shao, Yiyang and Long, Junfeng and Zakka, Kevin and Horowitz, Roberto and Abbeel, Pieter and Sreenath, Koushil},
  journal={arXiv preprint arXiv:2610.28480},
  year={2026}
}

@inproceedings{todorov2012mujoco,
  title={Mujoco: A physics engine for model-based control},
  author={Todorov, Emanuel and Erez, Tom and Tassa, Yuval},
  booktitle={2012 IEEE/RSJ international conference on intelligent robots and systems},
  pages={5026--5033},
  year={2012},
  organization={IEEE}
}

@inproceedings{guo2022generating,
  title={Generating diverse and natural 3d human motions from text},
  author={Guo, Chuan and Zou, Shihao and Zuo, Xinxin and Wang, Sen and Ji, Wei and Li, Xingyu and Cheng, Li},
  booktitle={2022 IEEE/CVF Conference on Computer Vision and Pattern Recognition (CVPR)},
  pages={5142--5151},
  year={2022},
  organization={IEEE}
}

@inproceedings{li2021ai,
  title={Ai choreographer: Music conditioned 3d dance generation with aist++},
  author={Li, Ruilong and Yang, Shan and Ross, David A and Kanazawa, Angjoo},
  booktitle={2021 IEEE/CVF International Conference on Computer Vision (ICCV)},
  pages={13381--13392},
  year={2021},
  organization={Ieee}
}

@inproceedings{li2023finedance,
  title={Finedance: A fine-grained choreography dataset for 3d full body dance generation},
  author={Li, Ronghui and Zhao, Junfan and Zhang, Yachao and Su, Mingyang and Ren, Zeping and Zhang, Han and Tang, Yansong and Li, Xiu},
  booktitle={2023 IEEE/CVF International Conference on Computer Vision (ICCV)},
  pages={10200--10209},
  year={2023},
  organization={IEEE}
}

@article{zhou2026returnloco,
  title={ReturnLoco: Return-Conditioned Sequential Policy Learning for Humanoid Locomotion},
  author={Zhou, Yi and Qiu, Jianbin and Liu, Zhitai and Rodr{\'\i}guez-Andina, Juan J and Ni, Fenglei},
  journal={IEEE Transactions on Industrial Electronics},
  year={2026},
  publisher={IEEE}
}

@article{radosavovic2024real,
  title={Real-world humanoid locomotion with reinforcement learning},
  author={Radosavovic, Ilija and Xiao, Tete and Zhang, Bike and Darrell, Trevor and Malik, Jitendra and Sreenath, Koushil},
  journal={Science Robotics},
  volume={9},
  number={89},
  pages={eadi9579},
  year={2024},
  publisher={American Association for the Advancement of Science}
}

@inproceedings{petrovich2023tmr,
  title={TMR: Text-to-motion retrieval using contrastive 3D human motion synthesis},
  author={Petrovich, Mathis and Black, Michael J and Varol, G{\"u}l},
  booktitle={2023 IEEE/CVF International Conference on Computer Vision (ICCV)},
  pages={9454--9463},
  year={2023},
  organization={IEEE}
}

@inproceedings{siyao2022bailando,
  title={Bailando: 3d dance generation by actor-critic gpt with choreographic memory},
  author={Siyao, Li and Yu, Weijiang and Gu, Tianpei and Lin, Chunze and Wang, Quan and Qian, Chen and Loy, Chen Change and Liu, Ziwei},
  booktitle={Proceedings of the IEEE/CVF conference on computer vision and pattern recognition},
  pages={11050--11059},
  year={2022}
}

@article{onuma2008fmdistance,
  title={FMDistance: A Fast and Effective Distance Function for Motion Capture Data.},
  author={Onuma, Kensuke and Faloutsos, Christos and Hodgins, Jessica K},
  journal={Eurographics (Short Papers)},
  volume={7},
  number={10},
  pages={83--86},
  year={2008}
}

@inproceedings{barquero2024seamless,
  title={Seamless human motion composition with blended positional encodings},
  author={Barquero, German and Escalera, Sergio and Palmero, Cristina},
  booktitle={2024 IEEE/CVF Conference on Computer Vision and Pattern Recognition (CVPR)},
  pages={457--469},
  year={2024},
  organization={IEEE}
}

@inproceedings{shafir2024human,
  title={Human motion diffusion as a generative prior},
  author={Shafir, Yonatan and Tevet, Guy and Kapon, Roy and Bermano, Amit},
  booktitle={International Conference on Learning Representations},
  volume={2024},
  pages={8717--8733},
  year={2024}
}

@article{bao2025deep,
  title={Deep reinforcement learning for robotic bipedal locomotion: a brief survey},
  author={Bao, Lingfan and Humphreys, Joseph and Peng, Tianhu and Zhou, Chengxu},
  journal={Artificial Intelligence Review},
  volume={59},
  number={1},
  pages={38},
  year={2025},
  publisher={Springer}
}

@article{xie2026kungfubot,
  title={Kungfubot: Physics-based humanoid whole-body control for learning highly-dynamic skills},
  author={Xie, Weiji and Han, Jinrui and Zheng, Jiakun and Li, Huanyu and Liu, Xinzhe and Shi, Jiyuan and Zhang, Weinan and Bai, Chenjia and Li, Xuelong},
  journal={Advances in Neural Information Processing Systems},
  volume={38},
  pages={62406--62433},
  year={2026}
}

@article{he2024omnih2o,
  title={Omnih2o: Universal and dexterous human-to-humanoid whole-body teleoperation and learning},
  author={He, Tairan and Luo, Zhengyi and He, Xialin and Xiao, Wenli and Zhang, Chong and Zhang, Weinan and Kitani, Kris and Liu, Changliu and Shi, Guanya},
  journal={arXiv preprint arXiv:2406.08858},
  year={2024}
}

@article{dong2026hafo,
  title={HAFO: A force-adaptive control framework for humanoid robots in intense interaction environments},
  author={Dong, Chenhui and Xu, Haozhe and Feng, Wenhao and Wang, Zhipeng and Zhou, Yanmin and Zhao, Yifei and He, Bin},
  journal={Control Engineering Practice},
  volume={173},
  pages={106978},
  year={2026},
  publisher={Elsevier}
}

@misc{mrzuang2026grit,
 author={{mrzuang}},
 title={{GRIT}: {Unitree G1} deployment code},
 howpublished={GitHub repository},
 year={2026},
 url={https://github.com/mrzuang/GRIT_teleop_deploy},
 note={Accessed: September 18, 2026}
}

@article{sun2024leveraging,
  title={Leveraging large language models for comprehensive locomotion control in humanoid robots design},
  author={Sun, Shilong and Li, Chiyao and Zhao, Zida and Huang, Haodong and Xu, Wenfu},
  journal={Biomimetic Intelligence and Robotics},
  volume={4},
  number={4},
  pages={100187},
  year={2024},
  publisher={Elsevier}
}

@inproceedings{araujo2026retargeting,
  title={Retargeting matters: General motion retargeting for humanoid motion tracking},
  author={Araujo, Joao Pedro and Ze, Yanjie and Xu, Pei and Wu, Jiajun and Liu, C Karen},
  booktitle={2026 IEEE International Conference on Robotics and Automation (ICRA)},
  pages={6097--6104},
  year={2026},
  organization={IEEE}
}

@article{makoviychuk2021isaac,
  title={Isaac gym: High performance gpu-based physics simulation for robot learning},
  author={Makoviychuk, Viktor and Wawrzyniak, Lukasz and Guo, Yunrong and Lu, Michelle and Storey, Kier and Macklin, Miles and Hoeller, David and Rudin, Nikita and Allshire, Arthur and Handa, Ankur and others},
  journal={arXiv preprint arXiv:2108.10470},
  year={2021}
}

\end{document}